%% file: paper.tex
\documentclass[11pt]{article}

\usepackage[preprint]{acl}

\usepackage{latexsym}
\usepackage{microtype}
\usepackage{booktabs}
\usepackage{amsmath}
\usepackage{xspace}
\usepackage{graphicx}
\usepackage{tikz}
\usetikzlibrary{positioning,fit,arrows.meta,calc}
\usepackage[most]{tcolorbox}
\usepackage{enumitem}
\usepackage{csquotes}   
\usepackage{float}   

\usepackage{fontspec}
\usepackage{polyglossia}
\setmainlanguage{english}
\setotherlanguage{spanish}
\setotherlanguage{arabic}

\newfontfamily\translitfont{CharisSIL}[Path=./fonts/, Extension=.ttf,
  UprightFont=*-Regular, BoldFont=*-Bold, ItalicFont=*-Italic, BoldItalicFont=*-BoldItalic]
\newfontfamily\arabicfont{Amiri}[Script=Arabic, Path=./fonts/, Extension=.ttf,
  UprightFont=*-Regular, BoldFont=*-Bold, ItalicFont=*-Italic, BoldItalicFont=*-BoldItalic]
\providecommand{\ar}[1]{\textarabic{#1}}
\newcommand{\translitChr}[1]{\translitfont{#1}}

\definecolor{boxfill}{HTML}{ECECE8}
\definecolor{boxline}{HTML}{7A7A72}
\definecolor{promptblue}{RGB}{36,74,122}

\newtcolorbox{prompt}[1]{enhanced, breakable, colback=promptblue!4, colframe=promptblue, boxrule=0.7pt, arc=2.5pt,
  left=7pt, right=7pt, top=5pt, bottom=5pt, borderline west={3pt}{0pt}{promptblue},
  coltitle=white, colbacktitle=promptblue, fonttitle=\sffamily\bfseries\small, title={#1},
  fontupper=\small, before upper={\setlength{\parskip}{5pt}\setlength{\parindent}{0pt}}, before skip=8pt, after skip=8pt}

\makeatletter
\newcommand{\ifreview}[2]{\ifacl@anonymize#1\else#2\fi}
\makeatother

\title{Automatic Transliteration of Aljamiado (Spanish Ajami) Historical Documents}

\author{\textbf{Matthias Gille Levenson}$^{2,1}$ \qquad \textbf{Olivier Brisville-Fertin}$^{1,2}$ \qquad \textbf{Thibault Clérice}$^{3}$ \\[4pt]
  $^{1}$ENS de Lyon \qquad $^{2}$CIHAM-UMR 5648, CNRS \qquad $^{3}$Inria \\[2pt]
  {\small\sffamily \{matthias.gille-levenson, olivier.brisville\}@ens-lyon.fr \qquad thibault.clerice@inria.fr}}

\definecolor{AljSrc}{HTML}{3B5B92}   
\definecolor{AljMod}{HTML}{2E7D4F}   
\definecolor{AljTgt}{HTML}{B5562B}   

\newcommand{\AljSrcLabel}{Source}
\newcommand{\AljModLabel}{Modified source}
\newcommand{\AljTgtLabel}{Target}

\newif\ifaljlabels \aljlabelsfalse
\newcommand{\aljsize}{\small}   

\newlength\aljindent  
\newlength\aljpad     
\newlength\aljgap     
\newlength\aljlabelsep

\tcbset{
  aljlayer/.style 2 args={
    enhanced, arc=0pt, outer arc=0pt,
    boxrule=0pt, leftrule=1.5pt,
    colframe=#1, colback=white,
    left=\aljpad, right=0pt, top=0.5pt, bottom=0.5pt,
    left skip=\aljindent, right skip=\aljindent,
    before skip=0pt, after skip=\aljgap,
    fontupper=\aljsize,
    overlay={\ifaljlabels
      \node[anchor=east, inner sep=0pt,
            font=\tiny\sffamily, text=#1]
        at ([xshift=-\aljlabelsep]frame.west) {#2};\fi},
  },
  aljtriple/.style={blank, before skip=0pt, after skip=2pt},
}

\newcommand{\aljsrc}[1]{%
  \begin{tcolorbox}[aljlayer={AljSrc}{\AljSrcLabel}]
    \translitfont{#1}\end{tcolorbox}}

\newcommand{\aljmod}[1]{%
  \begin{tcolorbox}[aljlayer={AljMod}{\AljModLabel}]
    \translitfont{#1}\end{tcolorbox}}

\newcommand{\aljtgt}[1]{%
  \begin{tcolorbox}[aljlayer={AljTgt}{\AljTgtLabel}, halign=right, after skip=0pt]
    \textarabic{#1}\end{tcolorbox}}

\NewDocumentCommand{\aljtriple}{o m m m}{%
  \begin{tcolorbox}[aljtriple]
    \IfValueT{#1}{{\hspace*{.5em}\scriptsize\sffamily\color{gray}#1\par}}%
    \aljsrc{#2}\aljmod{#3}\aljtgt{#4}%
  \end{tcolorbox}}

\newcommand{\aljswatch}[1]{\textcolor{#1}{\rule[-0.2ex]{1.5pt}{1.9ex}}}
\newcommand{\aljLegend}{%
  {\footnotesize\sffamily
   \aljswatch{AljSrc}\,\AljSrcLabel\quad
   \aljswatch{AljMod}\,\AljModLabel\quad
   \aljswatch{AljTgt}\,\AljTgtLabel}}

\newcommand{\chg}[1]{\textcolor{AljMod}{\textbf{#1}}}
\newcommand{\pmstd}[1]{{\scriptsize\,$\pm$\,#1}}
\newcommand{\AD}[1]{\textsc{Ad#1}\xspace}

\newcommand{\ns}[1]{\textcolor{gray}{#1}}
\definecolor{AblOcre}{HTML}{B8791A}
\newcommand{\helps}[1]{\textcolor{AljMod}{#1}}
\newcommand{\hurts}[1]{\textcolor{AblOcre}{#1}}
\begin{document}
\maketitle

\begin{abstract}
Aljamiado, Spanish written in Arabic script by the Muslim minorities of late medieval and early modern Iberia, remains difficult for non-specialists to access. Because the Arabic abjad leaves vowels and word boundaries underspecified, rule-based transliteration into Latin script is inherently ambiguous. Due to the lack of a sufficient amount of parallel data, we build synthetic training pairs from early modern Spanish texts, converted into abjad with an expert rule table and a noise model, and evaluate on 823 manually transliterated lines from 16 manuscripts, which we release. We compare a rule-based system, prompted large language models, LoRA-adapted mT5 and ByT5, and a byte-level recurrent model trained from scratch (25.8M parameters). Plain synthetic data does not beat the rule-based system on character error rate (CER, 9.1\%), but it cuts the word error rate of byte-level models by about 30 points. Writing Aljamiado-specific features into the synthetic data brings byte-level models to 6.0--6.5\% CER, and feeding them the rule-based output as a second input lowers it to 4.8\%, below Claude Opus~5.5 (6.2\%).
\end{abstract}

\section{Introduction}
The Arabic script (or abjad) is widely used by non-Arabic-speaking Muslim communities, from West and East Africa (Wolof, Swahili) to Southeast Asia (Malay, Javanese).\footnote{African languages written in abjad are called Ajami (<ar. \textit{\translitfont{ʿ}ajam}, ``non-Arab(ic)'').} Among European languages, Spanish is one of the few to have been written, over the course of its history, in Latin, Hebrew and Arabic scripts. 

Spanish written in Abjad is called Aljamiado. Aljamiado manuscripts were produced by Muslim minorities in the Christian kingdoms of the northern Iberian Peninsula 
(late 14th--early 17th c.). 
Reflecting late medieval and early modern linguistic stages of Spanish (mostly Aragonese), these texts preserve an Ibero-Islamic textual heritage of historical, philological and linguistic interest. Yet this heritage remains difficult for non-specialists to access: partly because of its archaic language or its Arabic influence resulting from translation, but above all because of the Arabic script in which it is written.

Since their identification at the end of the 18th century \cite{SilvestredeSacy1797}, Aljamiado texts have been transliterated according to different conventions, ranging from conservative transliteration--comparable to that applied to Arabic texts and intended for specialists \cite{MenendezPidal1902}--to regularisation or even modernisation aimed at greater readability for a Spanish-speaking audience~\cite{GuillenRobles1885}. %

\begin{figure}[t]
\centering\small
\resizebox{\linewidth}{!}{
\begin{tikzpicture}[>=stealth, every node/.style={inner sep=2pt}]
  \node (a) at (0,0) {\large\textarabic{ذَامَلَ اُلُرْاِڢُوَا}};
  \node[anchor=west] (b) at (3.1,0.55) {\texttt{ḏemala \textcolor{red}{u}lor\textcolor{red}{y}fue}};
  \node[anchor=west] (c) at (3.1,-0.55) {\texttt{ḏe mala olor y fue}};
  \draw[->, thick] (a.east) ++(0.05,0.1) -- node[above, sloped, font=\scriptsize] {rules} (2.95,0.5);
  \draw[->, thick, dashed, gray] (a.east) ++(0.05,-0.1) -- node[below, sloped, font=\scriptsize] {wanted} (2.95,-0.5);
  \node[font=\scriptsize, gray, anchor=west] at (6.2,0.55) {rule-based};
  \node[font=\scriptsize, gray, anchor=west] at (6.2,-0.55) {reference};
  \node[red] at (4.3,0) {$\neq$};
\end{tikzpicture}}
\caption{An example of ambiguities in Aljamiado transliteration.}
\label{fig:examples}
\end{figure}

Advances in Automatic Text Recognition (ATR) for the Arabic abjad~\cite{Smith2023} have recently been extended to Aljamiado~\cite{brisville-fertinIberoRomanceHandwritingArabic2026}. Their encouraging results open the way to new practical applications, including 
making the surviving manuscript collections better known and more widely used. Above all, automatic transliteration is key to removing the script barrier that stands between readers and these Islamic texts in Old Spanish. 

Aljamiado texts pose a particular challenge for automatic transliteration into Latin script. The Arabic abjad was not designed for Romance phonology: vowels are underspecified (e.g. [o/u] are not distinguished), several consonants lack a dedicated grapheme and spelling conventions vary across manuscripts or within them, with common traits such as word agglutination. As a result, deterministic rule-based transliteration from abjad to Latin script produces imperfect readings, bounded by the ambiguity of the source script. Learned models could overcome this limit, but annotated parallel corpora of Aljamiado are scarce, and to our knowledge no automatic transliteration of Aljamiado has been proposed so far. In this work, we investigate whether synthetic data and linguistically informed design choices can address both problems. We structure our research around the following research questions:

\begin{enumerate}[label=\textbf{RQ\arabic*}, leftmargin=*, itemsep=0.5em]
    \item \textbf{Synthetic supervision.} Can models trained on synthetically
    generated Aljamiado data learn to transliterate effectively, and
    exceed the performance ceiling set by the inherent ambiguity of
    rule-based approaches?

    \item \textbf{Aljamiado-specific features.} Does modelling features
    specific to Aljamiado writing, such as its orthographic conventions,
    diacritic usage, and scribal variation, during data generation improve
    the transliteration performance of learned models?

    \item \textbf{Rule-based priors.} Can the output of a rule-based
    transliteration system serve as a useful input to learned models?
    In other words, does it allow them to delegate systematic
    correspondences to the rules and concentrate their capacity on the
    phenomena that the rules cannot resolve?

    \item \textbf{Code-switching.} How well do models transliterate the Arabic passages quoted within Aljamiado lines?
\end{enumerate}

Our contributions are as follows. (i) present the first study of automatic Aljamiado transliteration and release a pipeline that generates synthetic Aljamiado--Latin pairs from early modern Spanish texts (including augmentation with Arabic letters, scribal profiles, and code-switching). (ii) We release the first manually annotated parallel test set for Aljamiado of 823 lines from 16 different manuscripts. (iii) We evaluate a range of models, from rule-based system to LLMs through RNNs and ``light'' transformers. We find that byte-level models trained on Aljamiado-aware synthetic data beat the rule-based baseline (RQ2), and feeding them its output as a second input (RQ3) brings CER down to 4.8\%, significantly below Claude Opus 5.5 (6.2\%), while Claude remains far better at word segmentation. Here, a 25.8M-parameter local model provides a credible alternative to a closed frontier model.

Section~\ref{sec:sota} reviews related work, Section~\ref{sec:corpus} presents the synthetic data and the test set, Section~\ref{sec:models} the models, and Section~\ref{sec:results} the results for each research question.

\section{State of the Art}\label{sec:sota}

\subsection{Transliterating Aljamiado Manuscripts}

The vast majority of Aljamiado texts are edited through a Latin back-transliteration (if we consider Aljamiado as transliteration itself). Dual editions that also include a transcription of the abjad represent only a small minority \cite[e.g.][]{MenendezPidal1902, Hoenerbach1965, GalmesdeFuentes1970, Kadri2015}.
Consequently,  
transliteration has, on the one hand, structured and conditioned the production of knowledge about these texts; on the other, the Latin alphabet remains the usual script both for the language of the texts and for present-day Spanish-speaking readers.

Schematically, these transliterations lie on a spectrum ranging from a quasi-palaeographic conservatism, in which almost every graphic element is converted \cite[e.g.][]{GalmesdeFuentes1975, Kontzi1974}, to a simplifying normalisation \cite[e.g.][]{MontanerFrutos2003, Paton2019}. In works aiming at a wider readership, the degree of regularisation may even reach that of modernisation and include translating Arabic loanwords \cite{LongasBartibas1915, Vazquez2007}. Such variation \cite[see][]{MontanerFrutos2006a} reflects the choices editors make when faced with the graphic specificities of Aljamiado, that is, the adaptations of the Arabic abjad to the medieval phonology of Spanish \cite[see][]{Montaner2026}. Editions from the 1970s to the 1990s, and even into the 2000s \cite[e.g.][]{Kontzi1974, MancebodeArevalo2003}, thus sought to preserve as many graphic features as possible in order to reduce back-transliteration ambiguities~\cite{GalmesdeFuentes1975}.


\paragraph{Ajamis and Aljamiado}

Even though automatic transliteration is a new approach to Aljamiado, there are other works on the transliteration of other Ajamis, specifically from West Africa. In Senegal, Wolof is written in two scripts (digraphia): speakers use both the Latin and Arabic script (Wolofal), which led to research on how to provide digital supports for their transliteration~\cite{naira-etal-2025-preserving}. Turkey finds itself in a similar setting, with a switch to the Latin alphabet in the early 20th century, leading to a need for the transliteration of its cultural heritage documents~\cite{https://doi.org/10.1155/2021/7152935}. In a reverse situation, Arabizi, the Latin written form of dialectal Arabic~\cite{seddah-etal-2020-building}, has been the focus of multiple papers on back-transliterating it to Arabic script~\cite{al2014automatic,shazal2020unified,hajbi2025transformer}.

\subsection{Transliteration }

\begin{figure*}[t]
    \centering
    \input{generation}
    \caption{Generation of the training pairs. The Spanish line is optionally augmented (RQ2): scribal letters and Arabic passages with their transliteration are written into the Latin target. The rule table then converts it to Abjad and the noise model is applied.}
    \label{fig:generation}
\end{figure*}

\citet{knight-graehl-1998-machine} show how complex (back-)transliteration is, a task needed to translate technical terms and named entities: changing script loses information, because phonemes have no counterpart and graphemes must be adapted, which increases ambiguity. According to \citet{karimiMachineTransliterationSurvey2011}, the main challenges of transliteration are the diversity and specific features of scripts, phonemes missing in the target language, ambiguity and variation in transliteration, and the choice of whether to transliterate at all. Two main families of methods can be distinguished: phoneme-based methods, which go through a phonetic representation to map one script onto another, and grapheme-based methods, which map graphemes directly. We use the latter.

Several approaches have been explored for the specific task of transliterating Ajami languages. \citet{fallDigraphieLanguesOuest2020} propose a rule-based method for transliterating Wolof (Latin script) into Ajami. The task of transliteration is considered a sequence-to-sequence transduction task in works such as \citet{BidirectionalAIPoweredTransliteration2025}, which uses a encoder--decoder system with RNNs and an attention mechanism to propose a bidirectional transliteration method. \citet{stricklandSystemesDecritureQualite2025} explore the use of tokenisation-free models of the ByT5 type for transliteration tasks into Roman script from various languages, including Arabic. 

More broadly, tokenisation-free models have been tested for low-resource natural language processing tasks. They tend to be more robust to graphical variation and noise in the input data \cite{xueByT5TokenFreeFuture2022, pagnoniByteLatentTransformer,zakershahrakHNetHierarchicalDynamic2025}, noise that is inevitably introduced by automated transcription or is inherent to historical European languages. As early as 2019, \citet{wu-cotterell-2019-exact} showed that a monotonic attention mechanism can achieve competitive results on named entity transliteration, given the nature of transliteration itself ($\approx$single direction).

Finally, regarding former states of language, we can see that the normalisation of historical written practices has attracted interest, namely regarding abbreviation expansion in  Latin manuscripts~\cite{clericePreEditorialNormalizationAutomatically2026} and early modern French normalisation, with results seemingly favouring an approach similar to neural machine translation \cite{bawden-etal-2022-automatic}.

\section{Corpus}\label{sec:corpus}

\subsection{Synthetic Dataset Building}
\label{sec:corpconst}

The training dataset is synthetically built. It is compiled from a large corpus of early-modern texts gathered as part of the OSTA project~\cite{gagojover_OldSpanishTextual_2018}. This historical corpus, contemporary with the Aljamiado production, was chosen on linguistic grounds, as it provides states of the language contemporary with the target texts.
100,000 examples were randomly selected from a sample of XML documents converted from OSTA (focusing on 1495--1650 documents), and then split into sentences. Each sample is normalised (case neutralisation, removal of punctuation, as it is absent from Aljamiado manuscripts), except for ramist letters. One of the authors, a specialist in Aljamiado, built a table of Latin-to-Abjad correspondences using regular expressions to select Latin n-grams, with ambiguous cases resolved by the probability of each candidate mapping: each character is mapped to one or $n$ possible outputs, each output being chosen with a fixed probability. 

\subsection{Dataset augmentation}
\label{sec:corpaug}

We build two versions of the dataset: plain synthetic data (\AD{1}) and target-aware synthetic data (\AD{2}, for RQ2; see Figure~\ref{fig:generation}).

\paragraph{\AD{1}} We introduce character loss after its arabicisation: this involves a first step of randomly adding and removing spaces in the source text in abjad order (with spaces being removed more frequently than they are added), or by targeting specific function words, prepositions or relative pronouns that are systematically fused with the following word (\textit{y}, \textit{que}, \textit{en}). The segmentation of the source text in Latin script is retained, in order to improve the learning of word boundaries (Figure~\ref{fig:ac1-example}). The vocalisation of the text in abjad is then altered: vowel marks are randomly removed to simulate the target data, both to enhance vocalisation capacities and to mimic the difficulty ATR has in detecting them.

\begin{figure}[H]
    \centering
    \aljtriple
      {En esto dixo el cauallero dela cruz ala reyna}
      {\chg{enesto} dixo el cauallero \chg{delacruz} ala reyna}
      {\chg{ءَانَاشْتُ} دِش ءَال ْكَاُلَارُ \chg{دَالَكرُزْ} اَلَ رَّاينَ}
    \caption{Sample of \AD{1}. \\ \aljLegend}
    \label{fig:ac1-example}
\end{figure}

\paragraph{\AD{2}} The second form of the dataset is aimed at answering RQ2: it is tailored to the Aljamiado target, retaining the augmentation made for \AD{1}. This augmentation targets the source Latin text, by including  graphemes that did not exist in Spanish, such as \d{h} transliterating \textarabic{ح}, in Arabic (Figure \ref{fig:ac2-example}). To carry out this introduction, we generated scribal profiles, so that incoherent combinations could not be found in the same original Latin and Abjad sample. Finally, we introduce semi-randomized code-switching, using a lexicon of terms that are inserted in the Latin, and which were manually transliterated (cf. Figure~\ref{fig:ac2-code-switching}).

\begin{figure}[h]
    \centering
    \aljtriple%
    {a otros echaua melezinas y hazian buena obra}%
    {\chg{ʿ}a otros echaua mele\chg{ẓī}nas y \chg{ḥ}azian buena obra}%
    {\chg{عَ}اُتْ رُشْ ءَ اجَّوَ مَالَا\chg{ظِ ﻳ}ﻨَشْ اِ \chg{َﺣ}ﺰِيَ نْ بُوَانَ اُبْرَ}
    \caption{\AD{2}, introduction of Abjad-specific phenomena.}
    \label{fig:ac2-example}
\end{figure}

\begin{figure}[h]
    \centering
    \aljtriple%
    {Discurso doze del Alaqueca}%
    {\chg{ḏ}iscurso \chg{su *arrūḥ}* \chg{ḏō}ze \chg{ḏ}el alaqueca}%
    {\chg{ذِ}شْكُرْ\chg{ش} \chg{شُأَلرُّوحْ} \chg{ذُو}زَا \chg{ذَ}الْ اَلَكَاك}
    \caption{\AD{2}, introduction of code-switching.}
    \label{fig:ac2-code-switching}
\end{figure}

\subsection{Evaluation dataset}

Our transliteration norms (app.~\ref{app:translitnorms}) aim to keep the features relevant to specialists without hindering readability: Arabic-specific consonants follow ISO~233-2 and DIN~31635 (e.g.\ \d{h}, \d{s}, \b{d}), Romance words keep their spelling except where the script is ambiguous (\textarabic{ب} <b/v>, \textarabic{ـُ} <o/u>), where modern orthography applies, Arabic words follow the forms attested in Latin-script Morisco texts, and word segmentation follows modern usage, with crasis marked by an apostrophe (<d'este>).

The evaluation dataset (test set) is drawn from the manually annotated transcription dataset IHRAS \cite{brisville-fertinIberoRomanceHandwritingArabic2026}: extracts of two to six pages were selected from 16 different manuscripts. 823 lines were transliterated, then manually revised and corrected according to our norms. The test lines ($\approx 37,700$ characters) share no line with the 39 development
lines of Section~\ref{sec:rulebase}, which come from another manuscript.

\section{Methodology}\label{sec:models}

In order to evaluate the difficulty of the task, its reliance on priors and to isolate specific phenomena, we introduce to our benchmark 5 large families of approaches: (1) a rule-based script, (2) in-context learning use of large language models (LLM), (3) LoRA~\cite{Hu2022} of popular small transformers, using subword- or byte-tokenizer, (4) use of \textit{ad-hoc} recurrent neural networks, (5) varying architectures or inputs to introduce a rule-based draft for the model to prepare its transliteration. All trained models are trained for a maximum of 10 epochs and across 3 seeds.

\subsection{Rule-based Baseline}
\label{sec:rulebase}

Based on expert knowledge, a series of regular-expression rules were written for the paper, focusing on character coverage and abjad idiosyncrasy. A first implementation of the rulebase parser was coded by hand, and it was further improved by Claude (Opus 5.5) in an agentic coding approach to reach the best scores against our manuscript development datasets, using 29 lines to fit the rules and 10 to evaluate it. The final rule-base approach includes contextual rules (word beginnings, word ends, rules for combining consonants and vowels, etc.).

\subsection{Large Language Model with Instructions}

We evaluate large language model (LLM) capacities to solve the task, in three different settings: frontier LLM with closed weights (Claude Opus 5.5, 15-12-26), open weights LLM (Mistral 5 Flash, 422B parameters), and locally runnable and quantized LLM (Qwen4 35B-A3B). The approach uses in-context learning, with the full development set used for the rule-based baseline, as well as a description of the task and the overall mapping between characters (prompt in app.~\ref{app:prompt}).

\subsection{Transformers: mT5 \& ByT5}

mT5 \cite{xueMT5MassivelyMultilingual2021} is a multilingual variant of T5 \cite{raffelExploringLimitsTransfer2020}, an encoder--decoder transformer~\cite{vaswaniAttentionAllYou2017} that casts every task as text-to-text generation. It was pre-trained on mC4 (101 languages) and uses a SentencePiece subword vocabulary of about 250k pieces. We fine-tune mT5 \texttt{small} with LoRA (rank 64, $\alpha=128$, dropout 0.1) on all linear layers, including the output projection (154M trainable parameters). The dev set is decoded greedily during training; at test time we use a beam of 5.

The mT5 tokenizer keeps the Latin target intact (no character lost on the test set) but maps the Arabic letter \ar{ڢ} (0.5\% of source characters) to \texttt{<unk>}, turns tabs into spaces (no explicit separator in the dual input), and cuts the Arabic into letter-sized pieces while covering the Latin with long subwords, which hides the letter-to-letter alignment that byte-level models see directly.

ByT5 \cite{xueByT5TokenFreeFuture2022} is a T5-style encoder--decoder model that does not use a tokenizer: it reads and generates UTF-8 bytes directly. We fine-tune ByT5 \texttt{small} with LoRA (rank 256, $\alpha=512$, no dropout) on all linear layers (100/400M trainable parameters). Decoding follows mT5, with a length cap of the source length in bytes plus 20.

\subsection{Byte-level recurrent model}\label{sec:rnn}

Besides LoRA adaptation of pre-trained models, we train from scratch a byte-level recurrent encoder--decoder with attention (25.8M parameters, app.~\ref{app:rnn}). Since it has seen neither Arabic nor Spanish before, it learns only from our synthetic data, which isolates the effect of each dataset and input design (RQ1--3). As Arabic characters map to Latin ones nearly monotonically, the task particularly suits recurrent models with attention~\cite{wu-cotterell-2019-exact,rosca2016sequencetosequenceneuralnetworkmodels}. The encoder is a convolution followed by a four-layer BiLSTM; the decoder is a two-layer LSTM with multi-head additive attention extended with location and coverage terms to discourage skipping or repeating the source. Training adds an auxiliary CTC loss, a guided-attention loss and scheduled sampling; we decode with a beam of 5.

\subsection{Dual-input approaches}

The rule-based transliteration (Section~\ref{sec:rulebase}) resolves most of the systematic correspondences but is limited by transliteration ambiguities and language knowledge. To address RQ3, we adapt our RNN models to support two inputs~\cite{JunczysDowmunt2018}: the Aljamiado source text and its rulebase transliteration.

\paragraph{Transformer models (di-mT5, di-ByT5)}

The dual-input variants of mT5 and ByT5 receive the Arabic source and the rule-based transliteration of the same line in a single input sequence, so the encoder--decoder architecture and the target stay unchanged. The input is the NFC Arabic line, a tab character, then the NFD transliteration produced by the rule-base. The draft adds about 120 bytes per line. As a result, the rule-base output can be reused through the self-attention layers by the model for learning some post-correcting features.

\paragraph{Dual-input RNN (di-RNN)}

 We feed the embedded inputs separately to the same encoder as the original RNN (same dimensions), add to each a learned vector $k$ to represent each source (Arabic-script or rule-base draft) and concatenate their memories along the time axis following \citet{Libovicky2017}. The initial state of the decoder is made of the sum of both final states. The CTC loss is applied to each source separately, and the guided-attention diagonal is defined for each source and normalised by its own length. Besides the added learned vector and the concatenation operations, the architecture and the number of parameters stay the same ($\approx$ 25.8M).

  \begin{figure}[t]
  \centering
  \resizebox{\linewidth}{!}{
  \begin{tikzpicture}[
    node distance=3.5mm and 5mm,
    box/.style={draw, rounded corners=2pt, minimum height=8mm, minimum width=24mm, align=center, font=\footnotesize},
    old/.style={box, fill=gray!12},
    same/.style={box, fill=blue!10},
    new/.style={box, fill=green!15, draw=green!50!black, thick},
    lab/.style={font=\tiny, text=black!70},
    arr/.style={-{Stealth[length=1.8mm]}, thick}]
    \node[old] (ar) {Arabic\\ {\tiny $T_\mathrm{ar}$ bytes}};
    \node[old, right=of ar] (rb) {rule-based draft\\ {\tiny $T_\mathrm{rb}$ bytes}};
    \node[same, below=5mm of ar] (e1) {encoder\\ {\tiny shared weights}};
    \node[same, below=5mm of rb] (e2) {encoder\\ {\tiny shared weights}};
    \node[draw, dashed, gray, rounded corners, fit=(e1)(e2), inner sep=1.5mm] (sh) {};
    \node[new, below=5mm of e1] (t1) {$+\,k_\mathrm{ar}$\\ {\tiny 768 d}};
    \node[new, below=5mm of e2] (t2) {$+\,k_\mathrm{rb}$\\ {\tiny 768 d}};
    \node[new, anchor=north west, minimum width=53mm] (cat) at ($(t1.south west)+(0,-3.5mm)$) {concatenate along time\\ {\tiny $(T_\mathrm{ar}+T_\mathrm{rb})\times 768$}};
    \node[old, below=of cat, minimum width=53mm] (dec) {decoder + attention (unchanged)};
    \node[new, dashed, minimum width=18mm, right=4mm of t2] (ctc) {CTC head\\ {\tiny per source}};
    \draw[arr] (ar) -- (e1); \draw[arr] (rb) -- (e2);
    \draw[arr] (e1) -- (t1); \draw[arr] (e2) -- (t2);
    \draw[arr] (t1) -- (t1 |- cat.north);
    \draw[arr] (t2) -- (t2 |- cat.north);
    \draw[arr] (cat) -- (dec);
    \draw[arr, dashed] (t2.east) -- (ctc.west);
    \draw[arr, dashed] (sh.east) -- ++(24.5mm,0) |- (dec.east) node[pos=.55, lab, below] {$\Sigma$ final states};
\end{tikzpicture}}
  \caption{Changes for the dual-input model (green) relative to the single-input model: the same encoder reads the Arabic and the rule-based draft, each memory gets a source tag, the memories are concatenated along time, the decoder
  starts from the sum of the two final states, and the CTC loss is applied per source. Grey and blue: unchanged.}
  \label{fig:rnn-dual-diff}
  \end{figure}

\section{Results}\label{sec:results}

We use three metrics to evaluate the quality of the different models: a Character Error Rate (CER), a Word Error Rate (WER), and a Segmentation Error Rate (SER)---that is, a CER focused solely on spaces. This last metric aims to evaluate the model’s quality under real-world HTR output conditions, one of the major limitations of which is the handling of spaces \cite{brisville-fertinIberoRomanceHandwritingArabic2026}. The results are presented in Table \ref{tab:test}: they show the inability of the chosen open LLMs to perform the task with in-context learning and a very strong reliability of the rule-based system overall.

\begin{table}[!ht]
    \centering\small
    \resizebox{\linewidth}{!}{%
    \begin{tabular}{lrrrr}
        \toprule
        Model & CER $\downarrow$ & CER (diac.) $\downarrow$ & WER $\downarrow$ & SER $\downarrow$ \\
        \midrule
        \multicolumn{5}{l}{\textit{Rule-based baseline (no training)}} \\
        Rulebase & 8.2 & 9.1 & 81.6 & 53.7 \\
        \midrule
        \multicolumn{5}{l}{\textbf{RQ1} \textit{Base synthetic data (\AD{1})}} \\
        mT5 & 19.6\pmstd{0.3} & 22.0 & 55.2\pmstd{0.8} & 28.2 \\
        ByT5 & 12.0\pmstd{0.5} & 14.4 & 49.8\pmstd{1.1} & 25.9 \\
        RNN & 11.8\pmstd{0.1} & 14.1 & 48.9\pmstd{0.5} & 23.8 \\
        \midrule
        \multicolumn{5}{l}{\textbf{RQ2} \textit{Augmented data (\AD{2})}} \\
        mT5 & 16.0\pmstd{0.2} & 17.1 & 49.0\pmstd{0.3} & 24.1 \\
        ByT5 & 5.8\pmstd{0.0} & 6.5 & 37.0\pmstd{0.3} & 18.7 \\
        RNN & 5.7\pmstd{0.2} & 6.0 & 37.0\pmstd{0.3} & 18.7 \\
        \midrule
        \multicolumn{5}{l}{\textbf{RQ3} \textit{Dual input (source + rule-based draft, \AD{2})}} \\
        di-mT5 & 12.9\pmstd{0.0} & 13.1 & 51.2\pmstd{0.2} & 28.1 \\
        di-ByT5 & 4.7\pmstd{0.2} & 5.0 & 36.4\pmstd{0.6} & 19.2 \\
        di-RNN & \textbf{4.6}\pmstd{0.2} & \textbf{4.8} & 35.2\pmstd{0.8} & 17.9 \\
        \midrule
        \multicolumn{5}{l}{\textit{Prompt with examples (one run)}} \\
        Claude Opus 5.5 & 4.8 & 6.2 & \textbf{18.5} & \textbf{4.7} \\
        Mistral 5 Flash & 21.3 & 22.7 & 75.3 & 41.1 \\
        Qwen4 35B-A3B & 50.7 & 54.0 & 86.1 & 46.4 \\
        \bottomrule
    \end{tabular}}
    \caption{Evaluation on manuscript data (823 lines). CER, WER and SER in \%; CER (diac.) also counts diacritics. Trained models: mean \pmstd{} standard deviation over three seeds.}
    \label{tab:test}
\end{table}

\subsection{RQ1: Is simple synthetic data generation enough?}

The results show that machine learning models fail to outperform rule-based transliteration, which provides a very strong baseline when agentic coding and domain expertise are combined (9.1\% CER). When models are trained with \AD{1}, using a pure Latin$\rightarrow$Arabic mapping from OSTA, the rule-based system outperforms them on the handwritten test set on CER. However, we observe the expected limits of the rule-base system: agglutination of words performed in Arabic leads to a very large space error rate and as a result a WER that follows the same trend. On the other hand, our synthetic data was enough for models to roughly reduce their WER by 30 percentage points and halve their SER. As expected for non-standard historical text, mT5 trails the byte-level models.

\subsection{RQ2: Is it worth encoding Aljamiado idiosyncrasies in the Latin text?}

On RQ2, using \AD{2} for training each model, we see that Byte-level models outperform the rule-based model, reducing their own CER by more than half, even more so for diacritics, which is to be expected as they are mostly used to represent Abjad specifics and were not present in \AD{1}. The impact on their WER and SER is somewhat limited ($\approx-24\%$ drop for both). We find that the gap between ByT5 and RNN stays within one standard deviation. Introducing Aljamiado features in the text does provide a large boost for the task.

\subsection{RQ3: Do rule-based outputs make useful inputs?}

Overall, when the rule-based output is introduced as an input, whether by lightly modifying the architecture for RNNs or by simply concatenating the inputs for *T5 models, we see a consistent reduction on CER metrics, while SER and WER remain relatively stable. Moreover, both di-RNN and di-ByT5 reach CER scores similar to Claude's, but fail to improve on SER and WER: this indicates a better handling of the transliteration at the character level but a worse language model that affects their ability to split words, which the rule-based input already did not handle well. A paired bootstrap test (1,000 resamples) finds the difference between di-RNN and Claude significant when  diacritics are scored ($p<0.001$), but not significant without them ($p=0.20$).

\subsection{RQ4: Code-Switching}

In Table~\ref{tab:arabic}, we see that code-switching always worsens results on Arabic text, with Arabic passages having consistently worse CER, sometimes quadrupled (ByT5/RNN on \AD{1}). Surprisingly, the rule-based system is quite resistant to it and actually performs slightly better than ByT5 \AD{2}. Overall, di-RNN is providing the strongest CER on Arabic, and one of the lowest gaps, probably benefiting from the original good input from the rule-based input.

\begin{table}[t]
\centering\small
\resizebox{\linewidth}{!}{%
\begin{tabular}{lrrrr}
    \toprule
     & \multicolumn{1}{c}{No Arabic} & \multicolumn{3}{c}{Lines with Arabic} \\
    \cmidrule(lr){2-2}\cmidrule(lr){3-5}
    Model & CER$\downarrow$ & Aljamiado$\downarrow$ & Arabic$\downarrow$ & $\Delta\downarrow$ \\
    \midrule
    \multicolumn{5}{l}{\textit{Rule-based (no training)}} \\
    Rulebase & 7.4 & 7.5 & 13.2 & \textbf{+5.7} \\
    \midrule
    \multicolumn{5}{l}{\textit{Base synthetic data (\AD{1})}} \\
    ByT5 & 7.2 & 10.1 & 37.8 & +27.7 \\
    RNN & 7.3 & 9.0 & 37.5 & +28.4 \\
    \midrule
    \multicolumn{5}{l}{\textit{Augmented data (\AD{2})}} \\
    ByT5 & 4.3 & 6.1 & 13.5 & +7.4 \\
    di-ByT5 & \textbf{3.6} & 4.2 & 10.6 & +6.4 \\
    di-RNN & 3.7 & 4.2 & \textbf{10.1} & +5.9 \\
    \midrule
    \multicolumn{5}{l}{\textit{Prompt with examples}} \\
    Claude Opus 5.5 & 3.7 & \textbf{4.1} & 11.3 & +7.2 \\
    \bottomrule
\end{tabular}}
\caption{CER (\%) split by the presence of Arabic: 491 lines without and 332 with passages quoted from Arabic (4,229 chars.). ``Aljamiado''` scores only the Aljamiado, as for ``Arabic''; $\Delta$ is the difference between the two scores.}
\label{tab:arabic}
\end{table}

\subsection{Ablation study of Aljamiado features}
\label{sec:ablation}

\AD{2} bundles many features, which dilutes the signal of each addition. We rebuild the training set with each feature as a switch (same sentences and seed) and train the RNN on them. The switches are the Latin letters that stand for Arabic sounds (dental, long vowels, \textit{ʿayn}, \textit{\d{h}}, Arabicised letters, \textit{q}, \textit{qü}), copula fusion, the Arabic passages, unvocalised passages and the three noise processes of \AD{1}. An \emph{additive} series adds them one by one to a noise-only set; a \emph{subtractive} series removes one at a time from the full \AD{2}. Each set is trained once and evaluated on the 823 lines (Table~\ref{tab:ablation}).

\begin{table}[t]
    \centering\small
    \begin{tabular}{lrrrr}
        \toprule
        & \multicolumn{2}{c}{Added} & \multicolumn{2}{c}{Removed} \\
        \cmidrule(lr){2-3}\cmidrule(lr){4-5}
        Feature & CER & $\Delta$ & CER & $\Delta$ \\
        \midrule
        None / all (\AD{2}) & 11.29 & & 5.81 & \\
        \midrule
        Dental letters & 10.19 & \helps{$-$1.11\,$\downarrow$} & 6.09 & \helps{+0.27\,$\uparrow$} \\
        Long vowels & 9.54 & \helps{$-$0.65\,$\downarrow$} & 6.24 & \helps{+0.43\,$\uparrow$} \\
        \textit{ʿayn} & \ns{9.36} & \ns{$-$0.17} & \ns{5.70} & \ns{$-$0.11} \\
        \textit{\d{h}--\b{h}} & 8.97 & \helps{$-$0.40\,$\downarrow$} & 6.05 & \helps{+0.24\,$\uparrow$} \\
        Other Arabic letters & 8.67 & \helps{$-$0.30\,$\downarrow$} & \ns{5.82} & \ns{+0.01} \\
        \textit{q}, \textit{qü} & 8.24 & \helps{$-$0.44\,$\downarrow$} & \ns{5.82} & \ns{+0.01} \\
        Copula fusion & 8.70 & \hurts{+0.46\,$\uparrow$} & \ns{5.93} & \ns{+0.11} \\
        Arabic passages & 6.05 & \helps{$-$2.65\,$\downarrow$} & 8.63 & \helps{+2.81\,$\uparrow$} \\
        Unvocalised passages & 5.81 & \helps{$-$0.23\,$\downarrow$} & \ns{5.92} & \ns{+0.10} \\
        \midrule
        Word gluing & --- & --- & \ns{5.94} & \ns{+0.13} \\
        Vowel-mark loss & --- & --- & 5.16 & \hurts{$-$0.65\,$\downarrow$} \\
        Space jitter & --- & --- & 7.45 & \helps{+1.64\,$\uparrow$} \\
        \bottomrule
    \end{tabular}
    \caption{Ablation of the Aljamiado features: CER (\%) of the byte RNN, one training per set. \emph{Added}: cumulative from the noise-only set, $\Delta$ against the row above. \emph{Removed}: full \AD{2} without the feature, $\Delta$ against the full \AD{2}. Green: the feature helps (CER lower when added, higher when removed); ochre: it hurts; gray: $|\Delta|\leq0.2$ (one seed standard deviation).}
    \label{tab:ablation}
\end{table}

\paragraph{Findings.} The main gain in the augmentations lies in letters, bringing 3.1 points (dental letters $-$1.1, long vowels $-$0.65), and the Arabic passages, with a single step of 2.65. Removing the latter from the full set is also the only costly removal among the Aljamiado features ($+$2.8); dentals and long vowels cost only $\approx0.35$ when removed from the full set, so the model learns them elsewhere, probably from the passages. Copula fusion is the one feature that hurts when added ($+$0.5). Among the noise, space jitter matters most: CER rises by $+$1.6 (SER goes from 18.9 to 42.8\%). Without word gluing the WER rises from 37.0 to 41.5\% with an unchanged CER, and without vowel-mark loss the CER \emph{improves} by 0.65: this noise is too strong for vocalised manuscripts. The gain of \AD{2} thus comes from letters and passages.

\subsection{Qualitative analysis}

\paragraph{Differences between models}

Most errors across the best models (Claude, di-ByT5, di-RNN) are  due to (in no particular order of importance and with a varying prevalence between them) (a) spelling ambiguities caused by the source (b/v, o/u, j/g, i/y, e/a, s/x), (b) language state discrepancy issues (s/ss, segmentation or absence of segmentation between tokens), (c) spacing and (d) Arabic transliteration. All models tend to resist word hyphenation (at the beginning or the end of the line), despite not being trained with such synthetic data.


Claude's punctual modernising  is often successful with regard to the early-modern graphic habits of the two trained models (\textit{\b{d}a\b{d}ivas} vs \textit{\b{d}a\b{d}ibas}; \textit{aves} vs \textit{abes}). But it also  tends to either over-normalise compared to them when it is not required (\textit{m\chg{e}nguar} for \textit{minguar}; 
dialectal erasures: \textit{lleg\chg{a}mos}/\textit{lleguemos} \textit{p\chg{er}sona}/\textit{presona}), or to choose historical variations (e.g. \textit{f\chg{e}zimos} for \textit{fizimos}, \textit{de\chg{ç}ian} for \textit{dezian}
)---keeping to the pre-modern linguistic stage the prompt gave it
---, resulting in additional noise on the historical phono-morphological signal. In general, it tends to ``fix'' the manuscript issues (missing or unexpected characters in the source), hiding the ``mistakes'' specific to the original material.

Claude also tends to vary between strict ISO transliteration of the Arabic parts of the text and application of the transliteration norms. It regularises Arabic by adopting current standards: \textit{rasūlu 'Llāhi, bismi 'Llāhi}. However, its priors lead to a good handling of code-switching, regardless of the harmonised or convergent adopted norms.

We do not see a largely different set of errors between di-ByT5 and di-RNN, except for the fact that ByT5 tends to insert characters a little more than others, and that the di-RNN model makes slightly fewer mistakes. It seems that errors are caused missing or wrong splits of clusters into words. Besides spacing and thus word boundaries, their main errors are caused by graphical ambiguities for [o/u] and <b/v>.

 
\paragraph{Progression of errors on a single architecture}

We follow the byte RNN across the conditions of RQ1--RQ3: the RNN trained on the original data, on the augmented data, and with the rule-based draft as input.

Trained on the original data, the RNN resolves much of the ambiguity that the rule-based system cannot but is worse overall, since it can only write what its training data contained: the scribal letters never appear, so <\b{d}> is wrong in 538 of its 574 occurrences, mostly written <t>, and <{\translitChr{ʿ}}> is never produced. It also adds many spurious letters.

The augmented data removes this class of errors almost entirely (<\b{d}>: 6 errors) and halves the total errors. A new byte-level error appears: invalid UTF-8 bytes, the model starting a multi-byte character it does not complete. The dual input removes these invalid bytes, reduces the spurious letters (insertions) and the <y/i> confusion, but it is not uniformly beneficial: <v> gets worse, probably because the rule-based draft always gives <b> for it.

One error survives every stage: the [u/o] ambiguity, which neither RQ2 nor RQ3 approaches resolve.

\section{Discussion}

We asked whether synthetic data can train models to transliterate Aljamiado beyond the ceiling of a rule-based system. A plain Latin-to-Abjad mapping is not enough: models trained on it segment words far better than the rules but make more character errors (RQ1). Writing Aljamiado-specific features into the synthetic data makes the difference, as byte-level models trained on it outperform the rule-based system on every metric (RQ2). Giving the rule-based output as a second input helps further: the dual-input RNN reaches the lowest CER of all systems, Claude Opus 5.5 included, while for mT5 it improves CER only (RQ3). Arabic passages remain harder for every performing system; the dual-input RNN transliterates them best, and the rule-based system degrades least (RQ4). Across all settings, byte-level models consistently outperform mT5. Finally, spacing noise, Arabic passages, and dentals are the most important features we introduced in the augmentation (RQ2) and the noise (RQ1).

Space remains a very large portion of the error, whatever the trained model, which can mean multiple things: either our models are unable to cope with historical Spanish, or we were not able to cover some idiosyncrasies of Aljamiado and historical Spanish regarding agglutination. This is the only part of the project where Claude Opus 5.5 was unbeatable and the rule-base baseline was beaten by every other approach.

From the perspective of the question, building larger dataset could help improve on the current results. What we see here is that ``frugal'' AI can still provide a very strong baseline and should not be overlooked in situations like transliteration, including for very low-resource situations. The di-RNN (25.8M parameters) trains in 2 GPU-hours (RTX3090) and transliterates the 823 test lines in 254 s on a CPU, locally and reproducibly, for a CER at least equal to Claude's.


\section*{Limitations}

Our test set is relatively small (823 lines from 16 manuscripts, 1 wrong character $=$ 0.003 CER points), and some phenomena, such as Arabic passages or rare graphemes, are represented by few examples. The synthetic training data is derived from printed Castilian texts, whereas most Aljamiado manuscripts reflect an Aragonese variety undergoing Castilianisation; the Latin-to-Abjad table, its probabilities and the noise model were designed by a single expert and may not cover every scribal practice. Moreover, in case of graphical ambiguities, the adopted norms apply the contemporary orthography instead of reconstructing pre-modern spelling habits. 

All systems were evaluated against a single transliteration convention (Section~\ref{sec:corpus}), and their outputs may not transfer directly to editions following other norms. Evaluation was run on manually revised transcriptions of the Arabic script rather than on ATR output, so errors from a full recognition pipeline are not measured. 

The rule-based system was refined on the same 39 development lines that serve as examples for the prompted LLMs, which may favour both. Results for Claude Opus 5.5 rely on a closed, versioned model and cannot be exactly reproduced. 

\section*{Ethical considerations}

The Aljamiado corpus is the cultural and religious heritage of the persecuted Muslim minorities of late medieval and early modern Iberia (under Christian domination), and many of its texts contain religious passages. Automatic transliterations are therefore drafts meant to support specialists and widen access to the texts, not substitutes for scholarly editions; they should be reviewed by experts before publication. The test set was transliterated and revised by one of the authors, a specialist in Aljamiado. The models we train are small and require little compute. 

\section*{Code and Data Availability}

The code for synthetic data generation, the rule-based system, model training and evaluation is available at \ifreview{\textit{Released on publication}}{\url{https://github.com/matgille/transaljamiado-acl}} under the MIT License. The evaluation dataset and the generated synthetic data are released under the Creative Commons Attribution-NonCommercial-ShareAlike 4.0 International License (CC BY-NC-SA 4.0).

\section*{Acknowledgments}

Claude Opus 5.5 was used as a coding assistant, including for the agentic refinement of the rule-based system (Section~\ref{sec:rulebase}), and to polish the LaTeX styling and the writing of this paper. It was also evaluated as a baseline. All scientific choices, analyses and final text are the authors' own.

\ifreview{}{L'infrastructure du Centre Blaise Pascal \cite{quemenerSIDUSSolutionExtreme2013} de l'ENS de Lyon a été utilisée pour entraîner les modèles. 

This work was partly funded through Biblissima+. Biblissima+ receives government funding administered by the ANR under the \enquote{\textit{Programme d’investissements d’avenir}}, which is part of \textit{France 2030}, reference \url{https://doi.org/10.67599/ANR-21-ESRE-0005}.

This work was partly funded by Thibault Clérice's Chaire Tremplin, part of the IA-Cluster PR[AI]RIE-PSAI project, which is publicly funded and managed by the French National Research Agency (ANR) as part of the France 2030 program, reference \url{https://doi.org/10.67599/ANR-23-IACL-0008}.}

\bibliography{custom}

\appendix

\section{Transliteration Norms}
\label{app:translitnorms}

As said above, norms for transliterating Aljamiado vary with the target readership. The norms adopted here aim to retain the features relevant to specialists without hindering readability, while reducing some ambiguities for back-transliteration.

The transliteration of consonants specific to Arabic is based on ISO~233-2 and DIN~31635 (e.g., \d{h}, \d{s}, \d{d}, \b{d}, \d{t}, \d{z}), with some adaptations. 
Anaptyctic vowels in consonant clusters and glides in  diphthongs or hiatus are not transliterated when they follow the usual pattern: \textarabic{كَالَامَانْسِيَ} <clemencia>.  

As far as possible, late-medieval and early-modern spelling is followed for Romance words (e.g. \textarabic{دِشَا} <dixe>), except in ambiguous cases: \textarabic{ب} could correspond to  <b/v> 
and \textarabic{ـُ} to <o> or <u>. In such cases, modern orthography is applied: \textarabic{دَابَاشْ} <debes>, 
\textarabic{بُّشِيَارُنْ} <pusieron>.

Arabic names and nouns are transliterated as Romance loanwords, following the forms attested in Latin-script manuscripts \cite[see][]{Lopez-Morillas2011, deVera2016}: \textarabic{اَلْكِتَابْ} <alquiteb>, \textarabic{مُوسَى} <M\=uce>.\footnote{For consistency, Arabic passages follow such orthographic integration: e.g., \ar{س} is \c{c} and long \textarabic{ـَا} /a\translitChr{ː}/, when palatalised to [e] by \textit{im\=ala}, is rendered <e>.}

Segmentation in Aljamiado, syntagmatic at best and arbitrary at worst, is regularised according to modern orthography (\textarabic{كُنَالَّشْ} <con ellas>), while pre-modern crasis is marked with an apostrophe (\textarabic{دَاشْتَا} <d'este>).\footnote{The only crasis left unmarked is that of the preposition <de> and the pronoun <él> due to morpho-syntactic ambiguity with the crasis <del>.}

\section{Prompt of the prompted baselines}
\label{app:prompt}

The three prompted baselines (Claude Opus~5.5, Mistral~5 Flash and the local Qwen4) receive exactly the same prompt: the system prompt below (three parts) and, as user message, the lines to transliterate in batches of 20. Only the call differs (temperature 0 for Mistral and Qwen4; Claude is called without tools or session, and the command line offers no temperature). The boxes give the text verbatim.

\begin{prompt}{System prompt, part 1: task, letters and reading rules}
Transliterate one line of aljamiado into Latin script, following the conventions below. The text is Spanish of the late Middle Ages and the early modern period (about the 15th to 17th century) written in Arabic script in a manuscript: the spelling is not modern and must not be modernised (keep forms such as \textit{grandia}, \textit{mesmo}, \textit{dīcho}, \textit{screyentes}, \textit{y} for `and'). Answer with the Latin line only, in lower case, no comment.

Consonant letters (Arabic = Latin):\\
\ar{د}=d\quad \ar{ش}=s\quad \ar{ص}=ṣ\quad \ar{ظ}=ẓ\quad \ar{ث}=ṯ\quad \ar{ذ}=ḏ\quad \ar{ض}=ḍ\quad \ar{ط}=ṭ\quad \ar{ح}=ḥ\quad \ar{خ}=ḫ\quad \ar{ع}=ʿ\quad \ar{ب}=b\quad \ar{ك}=c\quad \ar{س}=ç\quad \ar{ڢ}=f\quad \ar{غ}=g\quad \ar{ه}=h\quad \ar{ج}=j\quad \ar{ڧ}=q\quad \ar{ل}=l\quad \ar{م}=m\quad \ar{ن}=n\quad \ar{ر}=r\quad \ar{ت}=t\quad \ar{ي}=y\quad \ar{ز}=z

Reading rules (the text is vocalised; read it unit by unit, a unit being a letter with its marks):
\begin{itemize}\itemsep0pt
\item Vowel marks: fatha = a, damma = o (sometimes u), kasra = i.
\item A bare seat after a mark lengthens it: fatha + alif = e, kasra + ya = ī, damma + waw = ū, fatha + alif maqsura = á. After an emphatic letter (\ar{ص ض ط ظ ح خ ع}) fatha + alif = ā.
\item Shadda: \ar{بّ} = p, \ar{شّ} = x, \ar{جّ} = ch, \ar{رّ} = rr; other letters are doubled (\ar{لّ} = ll, \ar{نّ} = nn).
\item A glide after a vowel: kasra + ya + fatha + alif = ie, damma + waw + fatha + alif = ue (ia, io, ua, uo alike).
\item \ar{ك} before e or i is written qu.
\item Consonant + \ar{ر} clusters: \ar{كَار} + fatha = cre, \ar{غَرَ} = gra (the helper vowel of the first letter is not read).
\item An unmarked final \ar{ه} is silent; a lone \ar{اِ} is y; \ar{شُ} is su and \ar{شُشْ} is sus.
\item Several Latin words may be run together in one Arabic word: you may put spaces where Spanish words begin.
\item Latin letters of the target: plain a--z plus ç ḏ ṣ ṭ ẓ ṯ ḍ ḥ ḫ ʿ ñ and the long vowels ā ī ū ō á; no capitals.
\end{itemize}\end{prompt}

\begin{prompt}{System prompt, part 2: description of the corpus}
You are working on a corpus of aljamiado: Old Spanish (Castilian, 14th--17th century) written in Arabic script by Mudejars and Moriscos, and transcribed into Latin script by editors. What you must know:
\begin{itemize}\itemsep0pt
\item The Arabic is vocalised, but the vowel marks are those of an automatic recogniser or of a scribe: some are missing or wrong. Use the Spanish you expect to read to decide, do not follow the marks blindly.
\item Word boundaries are unreliable: function words (\textit{de, la, el, que, en, y, a}\ldots) are often written glued to the next word, and a space may fall inside a word. Re-segment into the Spanish words of the edition.
\item The edition keeps the old spelling (no modernisation) and writes the letters that Arabic distinguishes: ḏ for \ar{ذ}, ṭ ḥ ḫ ṣ ẓ ṯ ʿ where the Arabic letter is there, ī ō ū for long vowels, ç, x, q for \ar{ڧ}. Do not use ḏ for every d: only where the source has \ar{ذ}.
\item Passages that are really Arabic (names, quotations, formulas: \textit{Allah, Muḥammad, ṣallá Allahu ʿalay-hi, bi-smi}\ldots) are written in the edition between asterisks in a scholarly transliteration, e.g.\ *Muḥammad*, *ṣʿm*. Do the same for them.
\item The text is in the middle of a manuscript: a line may begin or end inside a word (a hyphen then closes the word, e.g.\ `especial-').
\item Answer with the Latin line only. Lower case except in the starred Arabic passages (names may be capitalised there).
\end{itemize}\end{prompt}

\begin{prompt}{System prompt, part 3: examples}
Examples (Arabic$\langle$TAB$\rangle$edition) from manuscript lines of the same corpus:\\
\texttt{<Arabic line 1>}$\langle$TAB$\rangle$\texttt{<edition line 1>}\\
\ldots\\
\texttt{<Arabic line 39>}$\langle$TAB$\rangle$\texttt{<edition line 39>}
\end{prompt}

\begin{prompt}{User message}
Transliterate the $n$ numbered Arabic lines below. Reply with exactly $n$ lines, each `NUMBER$\langle$TAB$\rangle$latin line', in the same order, nothing else (no comment, no blank line, no Markdown).

\texttt{1}$\langle$TAB$\rangle$\texttt{<Arabic line>}\\
\ldots
\end{prompt}

\section{Byte-level recurrent model: details}\label{app:rnn}

Figure~\ref{fig:rnn-arch} gives an overview of the architecture; the dual-input variant (Figure~\ref{fig:rnn-dual-diff}) keeps the same components and dimensions.

\paragraph{Encoder.} Source bytes are embedded (256 dimensions) and passed through a one-dimensional residual convolution (kernel 5), which gives each position a local view of the neighbouring letters. Four layers of bidirectional LSTMs \cite{Hochreiter1997,Schuster1997} (384 units per direction) follow, with residual connections, layer normalisation \cite{Ba2016} and variational dropout \cite{Gal2016}, which shares one dropout mask across the time steps of a sequence. The top layer concatenates the forward and backward states at each position; the resulting sequence of 768-dimensional states forms the memory $M$ ($T_{\mathrm{src}}\times 768$) that the decoder attends to.

\paragraph{Decoder.} The decoder is a two-layer LSTM that emits the target one byte at a time. At each step, its input is the embedding of the previous byte together with the previous attention context \cite{Luong2015}. The context is computed by four-head additive attention \cite{Bahdanau2015}, extended with a location term and a coverage term, i.e.\ convolutions over the previous and the accumulated attention weights \cite{Chorowski2015,Tu2016}, which discourage skipping or repeating a stretch of the source. The decoder state, the context and the byte embedding are combined by a linear layer with a $\tanh$, and a softmax whose weights are tied to the input embedding \cite{Press2017} gives the next-byte distribution. The decoder's initial state is computed from the final encoder states. At test time, we use beam search with a width of 5.

\paragraph{Training.} A linear CTC head \cite{Graves2006} on the encoder states predicts the target bytes and provides an auxiliary loss (weight 0.3; \citealp{Kim2017}). The main loss is cross-entropy with label smoothing of 0.1 \cite{Szegedy2016}. We randomly mask 5\% of the decoder input bytes and apply zoneout of 0.1 to the recurrent states \cite{Krueger2017}. To reduce the gap between training and inference, the proportion of decoder inputs replaced by the model's own predictions is gradually increased to 25\% (scheduled sampling; \citealp{Bengio2015}). Since the alignment is nearly monotonic, a guided-attention loss \cite{Tachibana2018} (weight 0.1) penalises attention mass far from the diagonal.


\begin{figure}[H]
\centering
\begin{tikzpicture}[
  node distance=4mm,
  box/.style={draw, rounded corners=2pt, minimum height=8mm, minimum width=30mm, align=center, font=\footnotesize},
  io/.style={box, fill=gray!12},
  enc/.style={box, fill=blue!10},
  dec/.style={box, fill=orange!15},
  aux/.style={box, fill=green!10, dashed},
  arr/.style={-{Stealth[length=1.8mm]}, thick}]
  \node[io]  (src)  {source bytes\\ {\tiny $T_\mathrm{src}$ bytes}};
  \node[enc, below=of src]  (emb) {embedding + Conv\\ {\tiny 256 d, kernel 5}};
  \node[enc, below=of emb]  (rnn) {4-layer BiLSTM\\ {\tiny 384 per direction}};
  \node[enc, below=of rnn]  (mem) {memory $M$\\ {\tiny $T_\mathrm{src}\times 768$}};
  \node[aux, below=of mem] (ctc) {CTC head\\ {\tiny training only, 260 symbols}};
  \node[io, right=13mm of src] (tin) {previous byte\\ {\tiny 256 d embedding}};
  \node[dec, below=of tin]  (lstm) {2-layer LSTM\\ {\tiny 768 units}};
  \node[dec, below=of lstm] (att)  {attention over $M$\\ {\tiny 4 heads, 512 d}};
  \node[dec, below=of att]  (out)  {tied softmax\\ {\tiny 260 symbols}};
  \node[io, below=of out]   (tgt)  {Latin bytes\\ {\tiny $T_\mathrm{tgt}$ bytes}};
  \foreach \a/\b in {src/emb, emb/rnn, rnn/mem, mem/ctc, tin/lstm, lstm/att, att/out, out/tgt}{\draw[arr] (\a) -- (\b);}
  \draw[arr] (mem.east) -- ++(8mm,0) |- (att.west);
  \draw[arr, dashed] (rnn.east) -- ++(3mm,0) |- (lstm.west);
\end{tikzpicture}
\caption{Byte-level BiLSTM encoder--decoder with attention. Dashed: the decoder starts from the final encoder states. The attention context is fed back to the decoder input.}
\label{fig:rnn-arch}
\end{figure}

\section{Full Code-Switching Results}

\begin{table}[H]
\centering\small
\resizebox{\linewidth}{!}{%
\begin{tabular}{lrrrr}
\toprule
 & \multicolumn{1}{c}{No Arabic} & \multicolumn{3}{c}{Lines with Arabic} \\
\cmidrule(lr){2-2}\cmidrule(lr){3-5}
Model & CER$\downarrow$ & Aljamiado$\downarrow$ & Arabic$\downarrow$ & $\Delta\downarrow$ \\
\midrule
\multicolumn{5}{l}{\textit{Rule-based (no training)}} \\
Rulebase & 7.4 & 7.5 & 13.2 & +5.7 \\
\midrule
\multicolumn{5}{l}{\textit{Base synthetic data (\AD{1})}} \\
mT5 & 14.7\pmstd{0.2} & 14.9\pmstd{0.2} & 51.5\pmstd{1.2} & +36.6\pmstd{1.1} \\
ByT5 & 7.2\pmstd{0.1} & 10.1\pmstd{1.4} & 37.8\pmstd{1.3} & +27.7\pmstd{1.9} \\
RNN & 7.3\pmstd{0.1} & 9.0\pmstd{0.2} & 37.5\pmstd{1.1} & +28.4\pmstd{1.0} \\
\midrule
\multicolumn{5}{l}{\textit{Dual input on \AD{1}}} \\
di-mT5 & 16.3\pmstd{0.1} & 17.9\pmstd{0.3} & 54.4\pmstd{0.3} & +36.4\pmstd{0.3} \\
di-ByT5 & 7.5\pmstd{0.0} & 9.5\pmstd{0.5} & 38.1\pmstd{1.7} & +28.6\pmstd{1.5} \\
di-RNN & 16.0\pmstd{1.9} & 20.4\pmstd{4.1} & 51.1\pmstd{3.1} & +30.7\pmstd{1.4} \\
\midrule
\multicolumn{5}{l}{\textit{Augmented data (\AD{2})}} \\
mT5 & 12.3\pmstd{0.1} & 13.9\pmstd{0.8} & 37.6\pmstd{0.1} & +23.7\pmstd{0.7} \\
ByT5 & 4.3\pmstd{0.1} & 6.1\pmstd{0.5} & 13.5\pmstd{0.4} & +7.4\pmstd{0.4} \\
RNN & 4.5\pmstd{0.1} & 5.6\pmstd{0.3} & 12.8\pmstd{0.2} & +7.2\pmstd{0.1} \\
\midrule
\multicolumn{5}{l}{\textit{Dual input (source + rule-based draft, \AD{2})}} \\
di-mT5 & 11.6\pmstd{0.1} & 12.2\pmstd{0.4} & 20.4\pmstd{0.9} & +8.2\pmstd{1.2} \\
di-ByT5 & \textbf{3.6}\pmstd{0.1} & 4.2\pmstd{0.3} & 10.6\pmstd{0.5} & +6.4\pmstd{0.4} \\
di-RNN & 3.7\pmstd{0.2} & 4.2\pmstd{0.0} & \textbf{10.1}\pmstd{0.4} & +5.9\pmstd{0.3} \\
\midrule
\multicolumn{5}{l}{\textit{Prompt with examples (one run)}} \\
Claude Opus 5.5 & 3.7 & \textbf{4.1} & 11.3 & +7.2 \\
Mistral 5 Flash & 22.1 & 21.6 & 18.1 & $-$3.6 \\
Qwen4 35B-A3B & 56.0 & 50.7 & 31.2 & \textbf{$-$19.5} \\
\bottomrule
\end{tabular}}
\caption{Complete version of Table~\ref{tab:arabic}: CER (\%) split by the presence of Arabic (491 lines without, 332 with passages quoted from Arabic), mean \pmstd{} standard deviation over three seeds for the trained models. $\Delta$ is Arabic minus Aljamiado, in points; bold: best of the column.}
\label{tab:arabic-full}
\end{table}

\section{Complete Details about the ablation}

\begin{table}[H]
\centering\small
\resizebox{\linewidth}{!}{%
\begin{tabular}{lrrrrr}
\toprule
Feature & CER $\downarrow$ & $\Delta$ & WER $\downarrow$ & SER $\downarrow$ & CER (diac.) $\downarrow$ \\
\midrule
\multicolumn{6}{l}{\textit{Added: cumulative, from the noise-only set ($\Delta$ against the row above)}} \\
noise only & 11.29 & & 48.57 & 24.54 & 13.70 \\
+ dental letters & 10.19 & \helps{$-$1.11\,$\downarrow$} & 45.58 & 24.19 & 11.05 \\
+ long vowels & 9.54 & \helps{$-$0.65\,$\downarrow$} & 43.69 & 22.96 & 10.47 \\
+ \textit{ʿayn} & \ns{9.36} & \ns{$-$0.17} & \ns{45.04} & \ns{24.08} & \ns{10.17} \\
+ \textit{\d{h}--\b{h}} & 8.97 & \helps{$-$0.40\,$\downarrow$} & 43.11 & 22.61 & 9.67 \\
+ other Arabic letters & 8.67 & \helps{$-$0.30\,$\downarrow$} & 43.50 & 22.94 & 9.23 \\
+ \textit{q}, \textit{qü} & 8.24 & \helps{$-$0.44\,$\downarrow$} & 43.90 & 23.75 & 8.75 \\
+ copula fusion & 8.70 & \hurts{+0.46\,$\uparrow$} & 43.06 & 22.75 & 9.28 \\
+ Arabic passages & 6.05 & \helps{$-$2.65\,$\downarrow$} & 36.50 & 18.62 & 6.46 \\
+ unvocalised passages & 5.81 & \helps{$-$0.23\,$\downarrow$} & 36.95 & 18.89 & 6.18 \\
\midrule
\multicolumn{6}{l}{\textit{Removed: full \AD{2} without the feature ($\Delta$ against the full \AD{2}, CER 5.81)}} \\
$-$ dental letters & 6.09 & \helps{+0.27\,$\uparrow$} & 38.16 & 20.09 & 6.41 \\
$-$ long vowels & 6.24 & \helps{+0.43\,$\uparrow$} & 37.67 & 18.78 & 6.51 \\
$-$ \textit{ʿayn} & \ns{5.70} & \ns{$-$0.11} & \ns{36.68} & \ns{18.81} & \ns{6.05} \\
$-$ \textit{\d{h}--\b{h}} & 6.05 & \helps{+0.24\,$\uparrow$} & 36.83 & 18.89 & 6.41 \\
$-$ other Arabic letters & \ns{5.82} & \ns{+0.01} & \ns{36.89} & \ns{19.03} & \ns{6.26} \\
$-$ \textit{q}, \textit{qü} & \ns{5.82} & \ns{+0.01} & \ns{36.57} & \ns{18.48} & \ns{6.24} \\
$-$ copula fusion & \ns{5.93} & \ns{+0.11} & \ns{37.18} & \ns{19.16} & \ns{6.36} \\
$-$ Arabic passages & 8.63 & \helps{+2.81\,$\uparrow$} & 43.44 & 23.21 & 9.09 \\
$-$ unvocalised passages & \ns{5.92} & \ns{+0.10} & \ns{37.41} & \ns{19.21} & \ns{6.20} \\
$-$ word gluing & \ns{5.94} & \ns{+0.13} & \ns{41.45} & \ns{21.60} & \ns{6.31} \\
$-$ vowel-mark loss & 5.16 & \hurts{$-$0.65\,$\downarrow$} & 36.58 & 19.15 & 5.44 \\
$-$ space jitter & 7.45 & \helps{+1.64\,$\uparrow$} & 64.80 & 42.77 & 7.89 \\
\bottomrule
\end{tabular}}
\caption{Complete ablation of the Aljamiado features (byte RNN, one training per set, 823 manuscript lines). Error rates in \%. Arrow, colours and gray as in Table~\ref{tab:ablation}; $\Delta$ is the change of the CER.}
\label{tab:ablation-full}
\end{table}

\begin{table}[H]
\centering\small
\begin{tabular}{llrr}
\toprule
Feature & Writes & \AD{2} (train) & Test \\
\midrule
Dental letters & \textit{\b{d}} (\ar{ذ}) & 65\,434 & 574 \\
 & \textit{\d{d}} (\ar{ض}) & 13\,688 & 6 \\
 & \textit{\d{t}} (\ar{ط}) & 10\,086 & 11 \\
Long vowels & \textit{\=\i} (\ar{ي}) & 33\,684 & 134 \\
 & \textit{\=o} (\ar{و}) & 11\,675 & 7 \\
 & \textit{\=u}  (\ar{و}) & 2\,756 & 43 \\
\textit{ʿayn} & \textit{ʿ} (\ar{ع}) & 14\,110 & 158 \\
\textit{\d{h}--\b{h}} & \textit{\d{h}} (\ar{ح}) & 18\,530 & 95 \\
 & \textit{\b{h}} (\ar{خ}) & 7\,052 & 15 \\
Other letters & \textit{\d{s}} (\ar{ص}) & 7\,213 & 76 \\
 & \textit{\b{t}} (\ar{ث}) & 3\,307 & 5 \\
 & \textit{\d{z}} (\ar{ظ}) & 3\,025 & 3 \\
\textit{q}, \textit{qü} & \textit{q}  (\ar{ڧ}) & 11\,263 & 55 \\
 & \textit{qü}  (\ar{ڧ}) & 203 & 2 \\
Arabic passages & \textit{*...*} & 13\,264 & 488 \\
\midrule
\multicolumn{4}{l}{\textit{Features without a letter to count}} \\
Copula fusion & \multicolumn{3}{l}{\textit{e} written \textit{y}} \\
Unvocalised passages & \multicolumn{3}{l}{10\,\% of the excerpts} \\
Word gluing & \multicolumn{3}{l}{90\,\% of the cases} \\
Vowel-mark loss & \multicolumn{3}{l}{6\,\% of the marks} \\
Space jitter & \multicolumn{3}{l}{4\,\% added, 7\,\% removed} \\
\bottomrule
\end{tabular}
\caption{The features of the ablation: what each switch writes in the Latin side, and how many times in the 93,511 lines of the full \AD{2} and in the 823 manuscript lines. Passages: number of passages between asterisks. For the other features, the rate of the generator.}
\label{tab:ablation-features}
\end{table}

\end{document}

%% file: generation.tex
\begin{tikzpicture}[
  font=\small, >=Stealth,
  box/.style={draw=black!80, line width=1pt, fill=boxfill, rounded corners=2pt, minimum height=9mm, align=center, inner sep=3pt},
  sub/.style={draw=black!80, line width=1pt, fill=boxfill, rounded corners=2pt, align=center, inner sep=2pt, minimum width=7.0cm, minimum height=8mm},
  ex/.style={font=\scriptsize\ttfamily, text=black!70, align=center},
  arr/.style={->, line width=1.3pt, draw=black!85}]

\node[box] (in) {\textbf{Spanish line}\\[-1pt]\scriptsize (Latin script)\\[-1pt]\scriptsize\ttfamily dixo dios que\ldots};
\node[sub, right=14mm of in] (a2) {\textbf{Arabic passages}\\[-1pt]\scriptsize Allah, Muḥammad, eulogies, terms\,: \texttt{*transliteration*}};
\node[sub, above=1.5mm of a2] (a1) {\textbf{Scribal letters}\\[-1pt]\scriptsize ḏ ḍ ṭ ḥ ḫ ʿa q ī ō ū\,: one scribe profile per line};
\node[sub, below=1.5mm of a2] (a3) {\textbf{Arabic-only letters}\\[-1pt]\scriptsize s$\to$ṣ\quad t$\to$ṯ\quad z$\to$ẓ\,: low rates};
\node[draw=black!80, line width=1pt, dashed, rounded corners=4pt, inner sep=3pt, fit=(a1)(a2)(a3),
      label={above:\textbf{Augmentation} (optional, seeded)}] (aug) {};

\node[box, below=12mm of aug.south -| in.west, anchor=north west] (tab) {\textbf{Rule table}\\[-1pt]\scriptsize Latin $\to$ abjad\\[-1pt]\scriptsize (passages kept as Arabic)};
\node[box, right=10mm of tab] (noi) {\textbf{Character dropout}\\[-1pt]\scriptsize space jitter\\[-2pt]\scriptsize targeted space\\[-2pt]\scriptsize vowel marks};
\node[box, right=10mm of noi] (out) {\textbf{Training pair}\\[-1pt]\scriptsize abjad $\to$ Latin target};
\node[ex, right=3mm of out] {target keeps\\ ḏ, ī, \ldots\\ and \texttt{*...*}};

\draw[arr] (in.east) -- (a2.west);
\draw[arr] (aug.south) -- ++(0,-6mm) -| node[pos=0.25, above, font=\scriptsize, text=black!70] {Latin target} ([xshift=-5mm]tab.north east);
\draw[arr, dashed] (in.south) -- node[right, font=\scriptsize, text=black!60] {off} (in.south |- tab.north);
\draw[arr] (tab) -- (noi);
\draw[arr] (noi) -- (out);
\end{tikzpicture}